%% file: main.tex
\documentclass[]{kling/kling}

\usepackage{microtype}
\usepackage{graphicx}
\clearcaptionsetup{sub}

\usepackage{amsmath}
\usepackage{amssymb}
\usepackage{xspace}
\usepackage{colortbl}
\usepackage{tabularx}
\usepackage{multirow}
\usepackage{enumitem}
\usepackage{wrapfig}

\fancypagestyle{firststyle}{%
  \fancyhf{}%
  \fancyfoot[C]{\thepage}%
  \fancyhead[L]{\raisebox{-23pt}[0pt][0pt]{\makebox[0pt][l]{\includegraphics[width=30mm]{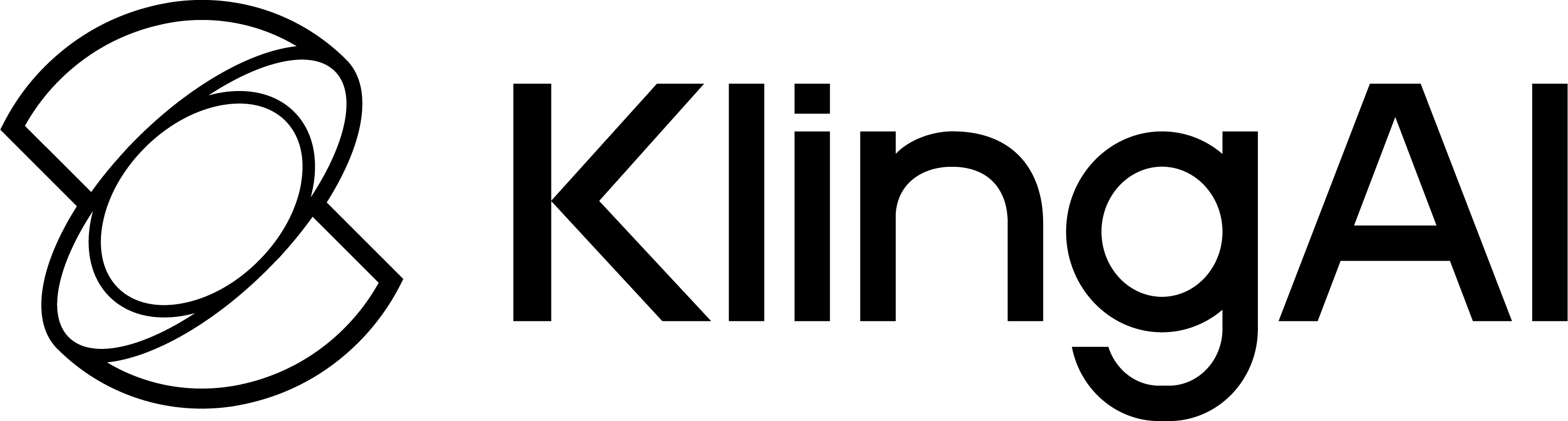}}\rule[-4pt]{\textwidth}{1pt}}}%
}

\DeclareTextFontCommand{\textbf}{\bfseries}
\definecolor{KlingTeal}{HTML}{16594A}
\newcommand{\klingrow}{\rowcolor{klingbg}}
\newcommand{\gain}[1]{\textcolor{KlingTeal}{{\boldmath\bfseries #1}}}
\newcommand{\method}{SearchEvo\xspace}

\newtcolorbox{klinginsight}[1][Note]{%
  enhanced,breakable,%
  colback=klingbg!55!white,%
  colframe=klinggreen!45,%
  boxrule=0.5pt,%
  arc=6pt,%
  fonttitle=\sffamily\bfseries\small,%
  coltitle=klinggreen,%
  colbacktitle=klingbg,%
  title={#1},%
  left=10pt,right=10pt,top=6pt,bottom=6pt%
}

\hypersetup{
  pdftitle={Rethinking Search Agents Beyond Weights: Harness Evolution via Recursive Self-Improvement},
  pdfauthor={Xikai Liu, Chunyang Li, Yingxin Li, Kaiyu Jiang, Bin Wen, Tingting Gao},
  pdfkeywords={SearchEvo; Agentic Search; Deep Research; Harness Engineering; Recursive Self-Improvement; Evaluation Metrology; Behavioral Attribution}
}

\title{\vspace{-0.85cm}Rethinking Search Agents Beyond Weights:\\Harness Evolution via Recursive Self-Improvement}
\headertext{Rethinking Search Agents Beyond Weights: Harness Evolution via Recursive Self-Improvement}
\author[*,\S]{Xikai Liu}
\author[*,\S]{Chunyang Li}
\author[*]{Yingxin Li}
\author[\dagger]{Kaiyu Jiang}
\author[\ddagger]{Bin Wen}
\author{Tingting Gao}
\affiliation{KlingAI Research}

\abstract{\small\linespread{0.97}\selectfont\input{sections/abstract}}

\begin{document}

\maketitle
\begingroup
\renewcommand\thefootnote{}%
\makeatletter\def\Hy@footnote@currentHref{footnote.0}\makeatother%
\footnotetext{\hspace*{-1.8em}$^{\S}$This work was conducted during the authors' internship at KlingAI.\\$^{*}$Equal contribution.\quad $^{\dagger}$Project leader.\quad $^{\ddagger}$Corresponding author (\email{wenbin@kling.ai}).}%
\endgroup

\vspace{-8pt}
\noindent
\begin{minipage}{\linewidth}
  \centering
  \includegraphics[width=0.91\linewidth]{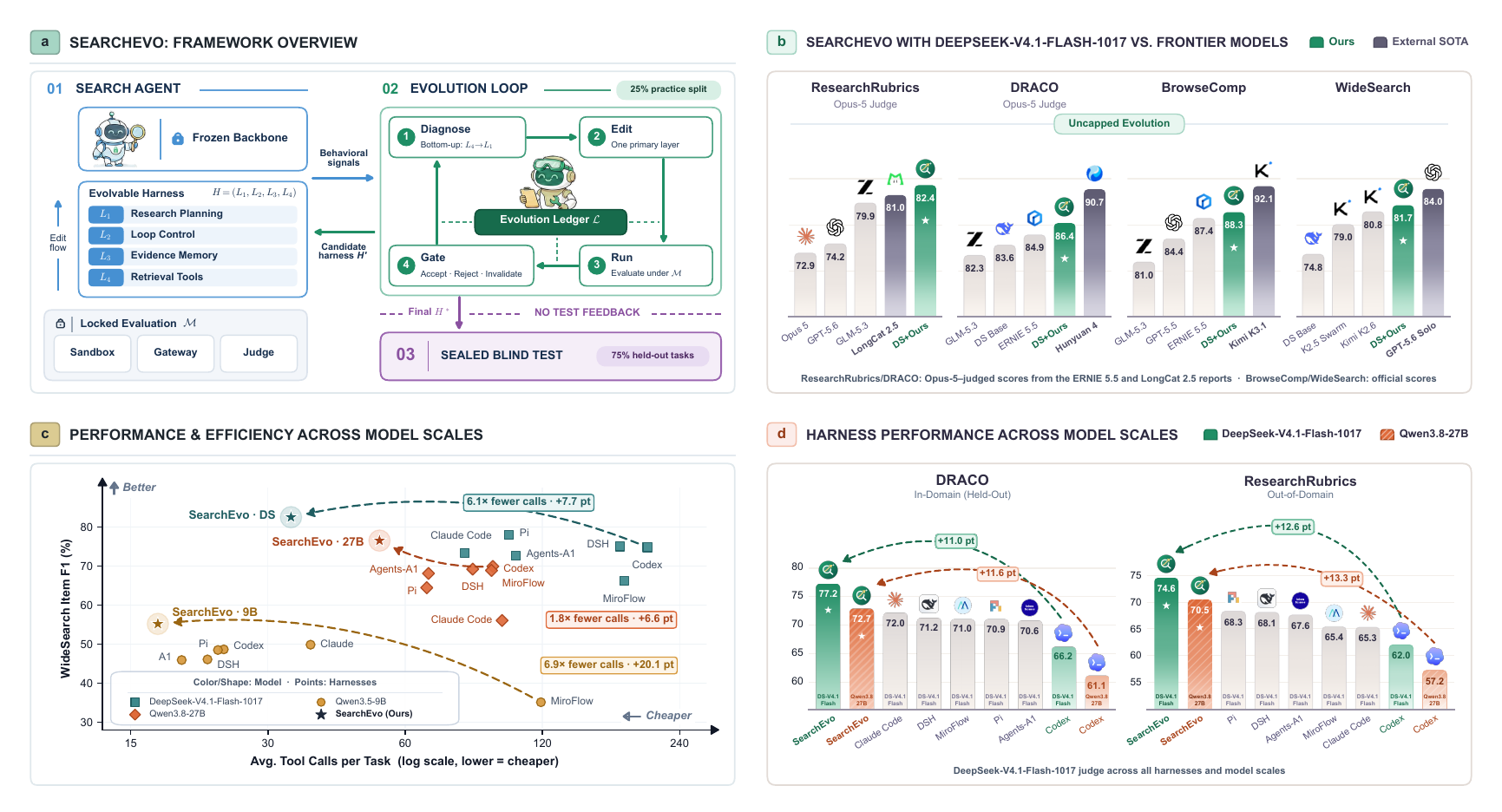}
  \vspace{-5pt}
  \captionsetup{font=footnotesize,hypcap=false}
  \captionof{figure}{\textbf{Overview of \method{} and its empirical results.} \textbf{(a)}~Practice-only layered evolution with sealed blind testing. \textbf{(b)}~Uncapped frontier comparison against comparable-scale models. \textbf{(c)}~WideSearch score and tool-call efficiency across three model scales. \textbf{(d)}~Controlled comparison vs.\ six external harnesses, where evolved $27\text{B}$ surpasses all $552\text{B}$ baselines.}
  \label{fig:hero}
\end{minipage}

\clearpage

\input{sections/introduction}
\input{sections/related-work}
\input{sections/preliminaryanalysis}
\input{sections/method}
\input{sections/experiments}
\input{sections/limitations}
\input{sections/conclusion}

\clearpage
\bibliographystyle{kling/plainnat}
\bibliography{paper}

\end{document}

%% file: sections/abstract.tex
A search agent's open-web capabilities depend not only on model weights but also on its harness, motivating test-time Harness Recursive Self-Improvement (Harness RSI). However, applying existing methods to open-web search presents challenges in verification, attribution, and editing: silent retrieval failures and noisy judge scores undermine verification, coupled layers without a causal ordering complicate failure attribution, and long, noisy execution trajectories make edit effects difficult to predict. We introduce \method{}, comprising two components: (1) a seven-layer decomposition that separates three \emph{Locked Evaluation Layers} (sandbox, zero-cache gateway, and judge) from four causally ordered \emph{Evolvable Execution Layers} (retrieval tools, evidence memory, loop control, and research planning); and (2) an evolution loop restricted to practice tasks that performs bottom-up diagnosis from judge-independent execution signals, applies ledger-guided single-layer edits, and filters candidates via a three-state acceptance gate. We evaluate \method{} on DRACO, ResearchRubrics, BrowseComp, and WideSearch using frozen \texttt{DeepSeek-V4.1-Flash-1017}, \texttt{Qwen3.8-27B}, and \texttt{Qwen3.5-9B} backbones. \method{} outperforms six external harnesses across model scales, improving DRACO scores by \gain{up to $10.1$ points} over the strongest external baseline, reducing tool calls by a factor of \gain{up to $6.9$}, and lowering end-to-end cost by \gain{up to $57\%$}. Under uncapped evolution, \texttt{DeepSeek-V4.1-Flash-1017} reaches \gain{$82.4$} on ResearchRubrics and \gain{$88.3\%$} accuracy on the full BrowseComp benchmark. These gains also generalize to unseen tasks. Harnesses evolved solely on the DRACO practice set transfer unchanged to ResearchRubrics, yielding zero-shot gains of \gain{up to $15.9$ points}.

%% file: sections/introduction.tex
\section{Introduction}
\label{sec:intro}

Recently, large language models (LLMs) have evolved from conversational systems into search agents that autonomously retrieve, verify, and synthesize information on the open web~\citep{yao2023react,jin2025searchr1,zheng2025deepresearcher,li2025websailor,wu2025webdancer}. Because the required information is scattered across heterogeneous sources, an agent typically needs to perform multiple rounds of search--read--verify interactions to gather sufficient evidence before producing a factual answer or a research report~\citep{mialon2024gaia,wei2025browsecomp,wong2025widesearch,du2025deepresearchbench,sharma2025researchrubrics,zhong2026draco}. Since the final output rests entirely on the evidence accumulated along the trajectory, how search is planned, when it terminates, how evidence is managed, and how web content is extracted directly govern output quality.

A search agent's capability is not determined by model weights alone, but depends equally on its surrounding harness. A harness is the runtime framework that surrounds the model, comprising prompts, tool interfaces, context management, runtime control, and so on. In multi-turn search tasks, each reasoning step of the model is conditioned on the context that the harness supplies. Therefore, even with identical models, different harnesses lead to different evidence-acquisition trajectories and yield markedly different outputs. Recent studies consistently show that varying the harness alone can substantially alter agent performance~\citep{yang2024sweagent,kapoor2025hal,zhang2026stop,yen2025slim}. For example, changing only the retrieval interface on BrowseComp-Plus shifts accuracy by over $14$ percentage points~\citep{chen2025browsecompplus}, and modifying context management on SWE-bench raises mean pass rates from $28\%$ to $49\%$~\citep{lewis2026samemodel}. These findings confirm that the harness is likewise a primary determinant of agent capability.

Existing harnesses, however, are built largely through manual design and empirical tuning, which is costly and transfers poorly across different models. Recent work has therefore proposed \textbf{harness recursive self-improvement (Harness RSI)}---a test-time closed loop in which an LLM-based \emph{optimizer} diagnoses failures from execution trajectories and evaluation feedback, then rewrites the harness while keeping model weights fixed. Each revised harness serves as the starting point for the next iteration, enabling iterative improvement without human intervention. The scope of optimization in this area continues to expand. Early methods iterate on prompts and textual memory using execution feedback~\citep{shinn2023reflexion,khattab2024dspy,opsahlong2024mipro,yuksekgonul2025textgrad,agrawal2025gepa}. Subsequent work modifies workflows, changing how task steps are organized and connected~\citep{hu2025adas,zhang2025aflow}. The most recent methods extend this scope to allow the optimizer to revise mechanisms such as tool use, context management, and termination logic~\citep{zhang2025dgm,dgmhyper2026,lee2026metaharness,lin2026ahe,xia2026rrsi,xu2026harness2,cig2026}. Despite these differences, all of these methods follow the same loop with three stages: \emph{verify} whether an edit yields a genuine performance gain, \emph{attribute} failures to the relevant harness components, and \emph{edit} those components accordingly.

Harness RSI has been validated primarily on tasks with deterministic verifiers, including coding, mathematical reasoning, and classification~\citep{hu2025adas,zhang2025aflow,zhang2025dgm,lee2026metaharness,lin2026ahe}. Yet it often fails to deliver stable gains in open-web search, where such feedback is unavailable. Our systematic analysis of search harnesses' execution pipelines and evaluation signals reveals failures across all three stages of the loop: \emph{verify}, \emph{attribute}, and \emph{edit}.

Specifically, our preliminary analysis identifies three failure modes in search tasks. (i) \emph{Verify} fails: distorted feedback obscures the effect of an edit. For example, silent retrieval faults and noisy LLM judges~\citep{zheng2023judging} introduce score variation unrelated to harness changes, making it difficult to distinguish genuine gains from noise. (ii) \emph{Attribute} fails: observable symptoms do not uniquely identify their causes. Sequential dependencies across retrieval, extraction, context management, and budget control allow distinct faults to produce similar symptoms, while module-based partitions provide no causal ordering to guide diagnosis. (iii) \emph{Edit} fails: the effects of modifications are difficult to predict. Long, low-signal trajectories and capacity-dependent responses make seemingly beneficial changes unreliable, requiring isolated execution to establish each edit's actual contribution.

To address the failures of these three stages, we propose \textbf{\method} (\Cref{sec:method}), a test-time harness recursive self-improvement framework for open-web search. Keeping model weights strictly frozen, \method{} comprises two parts. (i)~\emph{Seven-layer harness breakdown.} \method{} separates four \emph{Evolvable Execution Layers} governing search behavior from three \emph{Locked Evaluation Layers} safeguarding evaluation integrity. Ordered along upward evidence flow from bottom ($L_4$) to top ($L_1$), where lower-layer defects propagate upward, the Evolvable Execution Layers progress from \emph{Retrieval Tools} ($L_4$) for tool schemas, web search, and page extraction, to \emph{Evidence Memory} ($L_3$) for external notes and context compaction, \emph{Loop Control} ($L_2$) for hard budgets, output recovery, and multi-pass loops, and \emph{Research Planning} ($L_1$) for multi-stage workflows and system instructions. Beneath them, the Locked Evaluation Layers form a fixed floor beyond the optimizer's reach: a container \emph{Sandbox} blocking direct public internet access, a proxy \emph{Gateway} enforcing anti-leakage blocklists, disabled cross-run caching, and error logging, and a version-pinned \emph{Judge} assigning zero to missing, empty, or timed-out outputs. (ii)~\emph{Evolution loop.} The outer optimizer \textsc{Evolver} runs the Diagnose--Edit--Run--Gate loop exclusively on the $25\%$ practice split, reserving the remaining $75\%$ for final isolated blind evaluation. The system combines judge-independent behavioral signals with evaluation scores to diagnose failures from the bottom up. Guided by the evolution ledger, it proposes general-purpose edits focused on a single primary layer, specifies the expected gains in advance, and evaluates each candidate on the practice set. A three-state gate accepts effective updates (\texttt{Accept}), rolls back ineffective edits (\texttt{Reject}), or invalidates runs affected by infrastructure faults for repair and re-evaluation (\texttt{Invalidate}). All outcomes are recorded in the ledger.

We evaluate \method{} on three frozen backbones (\texttt{DeepSeek-V4.1-Flash-1017} at $552\text{B}$, \texttt{Qwen3.8-27B}, and \texttt{Qwen3.5-9B}) across four open-web benchmarks covering report generation (DRACO, ResearchRubrics) and verifiable answer synthesis (BrowseComp, WideSearch). Across every model scale and benchmark, \method{} outperforms six open-source external harnesses, leading the strongest baseline by \gain{up to $10.1$ points} on report generation, \gain{$17.0$ percentage points} on BrowseComp100, and \gain{$6.6$ Item~F1 points} on WideSearch. Notably, evolved \texttt{Qwen3.8-27B} (\gain{$74.12$} DRACO, \gain{$70.51$} ResearchRubrics) surpasses all six external harnesses paired with the $552\text{B}$ backbone. Harnesses evolved solely on the $25$-task DRACO practice split yield monotonic blind-test gains of \gain{up to $15.9$ points} on both held-out DRACO and unseen ResearchRubrics without modification. Under uncapped evolution, \texttt{DeepSeek-V4.1-Flash-1017} with \method{} reaches \gain{$82.4$} on ResearchRubrics and \gain{$86.4$} on DRACO (\texttt{Opus~5} judge), \gain{$88.3\%$} accuracy on full BrowseComp, and \gain{$81.7\%$} Item~F1 on WideSearch without further modification (\gain{$82.5\%$} after task-specific evolution). Crucially, these gains come with higher execution efficiency: \method{} reduces tool calls by \gain{up to $6.9\times$}, cuts duplicate page fetches by \gain{up to $88\%$}, raises fetch-to-citation conversion by \gain{up to $8.1\times$}, and lowers WideSearch end-to-end cost by \gain{$57\%$}.

Our main contributions are as follows:
\begin{klinginsight}[Summary of Contributions]
\begin{enumerate}[leftmargin=1.4em,itemsep=2pt,topsep=1pt]
    \item We identify why existing Harness RSI methods fail to carry over to open-web search. Their loop presupposes deterministic execution feedback, whereas silent failures, component coupling, and long-horizon noise in search tasks cause the verify, attribute, and edit stages to fail simultaneously.
    \item We propose \method, which is, to the best of our knowledge, the first test-time harness recursive self-improvement framework for open-web search. It separates three fixed \emph{Locked Evaluation Layers} from four \emph{Evolvable Execution Layers} ordered along upward evidence flow across Retrieval Tools, Evidence Memory, Loop Control, and Research Planning, keeping evaluation signals trustworthy while allowing failures to be localized bottom-up. Driven by \textsc{Evolver} on a practice set, its Diagnose--Edit--Run--Gate loop pairs constrained single-layer edits with a three-state verification gate, an evolution ledger, and escalation to executable loop control, making every edit testable and traceable.
    \item We validate \method{} on frozen models at three scales and on four search benchmarks. At every scale it surpasses six existing harnesses (by \gain{up to $10.1$ points} on report generation and \gain{$17.0$ pp} on BrowseComp100) while reducing tool calls by \gain{up to $6.9\times$} and end-to-end cost by \gain{up to $57\%$}; it evolves autonomously from a minimal seed harness, enabling a \gain{$27\text{B}$} model to surpass a \gain{$552\text{B}$} model paired with existing harnesses; and the evolved harnesses transfer unchanged to unseen benchmarks with \gain{up to $15.9$-point} zero-shot gains while reaching \gain{$82.4$} on ResearchRubrics and \gain{$88.3\%$} on full BrowseComp under uncapped evolution.
\end{enumerate}
\end{klinginsight}

%% file: sections/related-work.tex
\section{Related Work}
\label{sec:related}

\textbf{Agentic Web Search and Deep Research.}
Agentic web search integrates retrieval into an iterative decision-making process, allowing language models to formulate queries, inspect webpages, and refine subsequent actions based on accumulated evidence. ReAct~\citep{yao2023react} interleaves reasoning with tool use, establishing a widely adopted paradigm for interactive information gathering. Deep research extends this process to longer-horizon tasks that require decomposing broad questions, reconciling information across sources, and synthesizing evidence into coherent, citation-supported reports.

Existing approaches improve these capabilities through model training and system design. Training-based methods develop search and reasoning policies from interaction trajectories and task feedback. Search-R1~\citep{jin2025searchr1} explores reinforcement learning for reasoning with search engines, while DeepResearcher~\citep{zheng2025deepresearcher}, WebDancer~\citep{wu2025webdancer}, and WebSailor~\citep{li2025websailor} investigate training strategies for multi-step web exploration and research. System-oriented approaches instead focus on organizing tools and managing information during execution. MiroFlow~\citep{miromind2026miroflow,miromind2026mirothinker} and Agents-A1~\citep{bai2026agentsa1} combine search, webpage processing, and multi-step execution to support complex research tasks. Related work on long-horizon context management~\citep{yen2025slim} examines how to retain useful evidence while controlling the growth of interaction histories. Together, these efforts address both the acquisition of relevant information and its effective use in subsequent reasoning and synthesis.

\textbf{Harness-Level Recursive Self-Improvement.}
Early studies, such as ADAS~\citep{hu2025adas} and AFlow~\citep{zhang2025aflow}, formulate agent architecture and workflow design as automated search problems, while STOP~\citep{zelikman2024stop}, SICA~\citep{robeyns2025sica}, DGM~\citep{zhang2025dgm}, and Hyperagents~\citep{dgmhyper2026} further explore recursive self-improvement through modifications to agents' own implementations and even their improvement mechanisms. Recent research has shifted toward more general harness evolution: Meta-Harness~\citep{lee2026metaharness} and RHO~\citep{pan2026rho} leverage historical execution traces to guide iterative optimization; AHE~\citep{lin2026ahe}, RiseHarness~\citep{wang2026riseharness}, and HarnessEvolve~\citep{jiang2026harnessevolve} exploit runtime observability and trajectory analysis for targeted refinement; and HarnessBank~\citep{luo2026harnessbank}, HarnessLens~\citep{xu2026harnesslens}, and RRSI~\citep{xia2026rrsi} focus on the effective validation and reliable selection of candidate modifications. In information-seeking tasks, MemEvolve~\citep{zhang2026memevolve}, HarnessX~\citep{chen2026harnessx}, LiteEvo~\citep{choi2026liteevo}, and MULTILOOP~\citep{gottesman2026multiloop} have also explored the automated evolution of memory mechanisms, harness components, and multi-agent architectures. However, open-web search is characterized by environmental non-stationarity, silent execution failures, and difficulty in verifying intermediate outcomes. The implications of these characteristics for harness self-improvement remain insufficiently investigated.

%% file: sections/preliminaryanalysis.tex
\section{Preliminary Analysis}
\label{sec:preliminary}

\begin{figure}[!t]
\centering
\includegraphics[width=\linewidth]{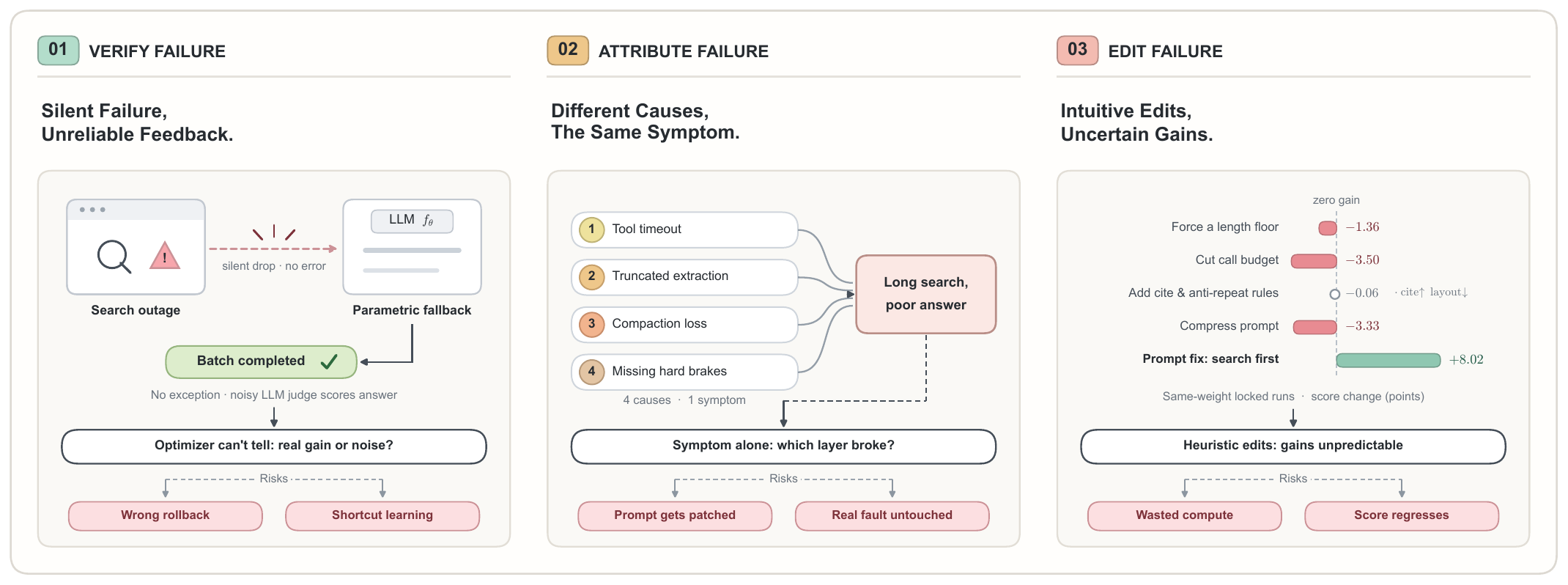}

\caption{\textbf{Three failure modes of Harness RSI in open-world web search.} Transplanting code-centric Harness RSI loops directly to open-web search breaks all three optimization stages simultaneously: \textbf{(01)~Verify failure:} silent retrieval outages trigger parametric-memory fallback without raising runtime exceptions while noisy LLM judges perturb scores; \textbf{(02)~Attribute failure:} sequential coupling across tools, extraction, compaction, and loop control collapses four distinct faults into the same observable symptom; and \textbf{(03)~Edit failure:} under locked same-weight evaluations, intuitive heuristic modifications frequently regress or cancel out, whereas a targeted four-line search-first contract fix yields $+8.02$\,pt.}
\label{fig:failures}
\end{figure}

Before introducing \method{} in \Cref{sec:method}, we examine why existing Harness RSI loops---effective on coding, mathematical reasoning, and classification tasks equipped with deterministic verifiers---fail to deliver reliable gains when transplanted directly to open-world web search. Every Harness RSI iteration cycles through three stages: \emph{verify} (deciding whether an edit truly improved performance), \emph{attribute} (localizing the faulty harness component), and \emph{edit} (proposing the next modification). Auditing the execution pipeline and evaluation signals of search harnesses reveals that the absence of deterministic execution feedback breaks all three stages simultaneously (\Cref{fig:failures}), motivating each architectural component of our framework.

\textbf{Verify failure: distorted feedback signals.}
The verify stage requires that the evaluation score faithfully reflect the effect of an edit. In search tasks, however, scores are perturbed by factors unrelated to the harness edit, and these perturbations are often not accompanied by any explicit error. For example, when a retrieval tool fails, the model may fall back on parametric knowledge and continue to answer; the run completes normally and the fault goes unnoticed. Likewise, open-ended reports are scored by LLM judges~\citep{zheng2023judging}, and the same report may receive different scores from different judges, or even from the same judge across repeated evaluations. Consequently, the optimizer can hardly distinguish genuine performance gains from environmental fluctuation: it may roll back effective edits and retain ineffective ones.

\textbf{Attribute failure: symptoms do not identify causes.}
The attribute stage requires that a failure be localized to a specific harness component. In search tasks, however, a trajectory passes successively through tool invocation, web-page extraction, context management, and budget control. These components are coupled in sequence, and faults in different components often manifest as the same symptom. For example, the observation that an agent ``searches for a long time yet fails to deliver a high-quality answer'' may stem from tool timeouts or empty returns, from page content truncated during extraction, or from context compaction that discards early evidence and triggers repeated retrieval. Even when existing methods partition the harness into components such as prompts, tools, and memory, the partition merely enumerates software modules in parallel; the components carry no temporal or causal order and therefore give no indication of where diagnosis should begin. Consequently, the optimizer can only choose what to modify freely on the basis of final scores and full trajectories; it frequently modifies several components within a single iteration, or repeatedly modifies components unrelated to the actual fault.

\textbf{Edit failure: unpredictable effects of edits.}
The edit stage requires that a proposed edit deliver its expected benefit. In search tasks, however, trajectories are long and have a low signal-to-noise ratio, so intuitive edits are often ineffective or even counterproductive. For example, enlarging the context window would intuitively retain more web content and thus reduce evidence loss; in practice, the added capacity is mostly occupied by low-signal web text, the retention of key evidence does not improve, and scores remain almost unchanged. Similarly, batched parallel retrieval would intuitively broaden information coverage; in practice, the multiplied results must all be read and filtered by the model, so cost grows severalfold while useful evidence does not grow in proportion. As a further example, adding a self-check pass would intuitively fill in omissions. This indeed helps small models with limited single-pass capacity, but larger models already produce fairly complete results in a single pass, and the additional rewriting pass introduces redundancy and drifts from the original content, which degrades performance. Consequently, the optimizer can hardly infer the benefit of an edit in advance and must test it by actual execution; and if an iteration modifies several places at once, the source of any score change cannot be determined.

%% file: sections/method.tex
\section{Method: SearchEvo}
\label{sec:method}

\begin{figure}[!t]
\centering
\includegraphics[width=\linewidth]{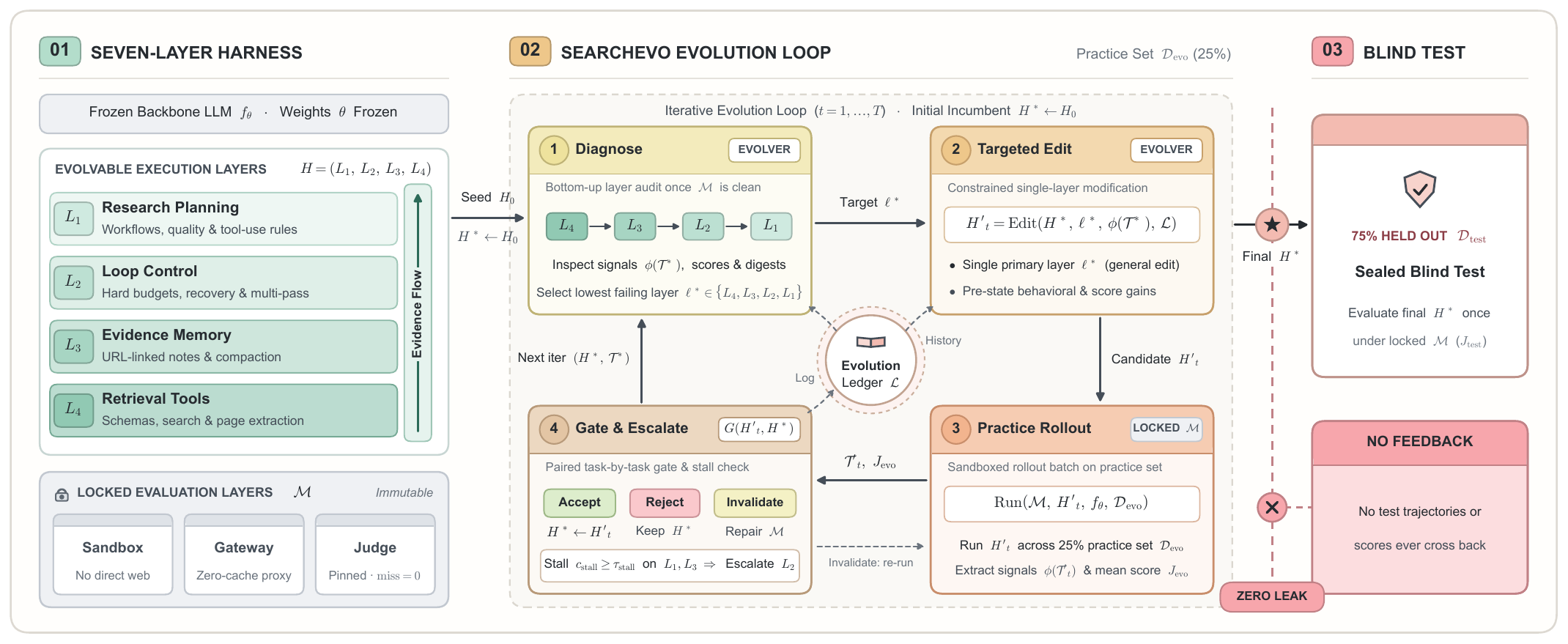}
\caption{\textbf{\method{} framework.} \textbf{(01)} Around frozen backbone $f_\theta$, the harness separates four Evolvable Execution Layers $H=(L_1~\text{Research Planning},\, L_2~\text{Loop Control},\, L_3~\text{Evidence Memory},\, L_4~\text{Retrieval Tools})$ ordered along upward evidence flow ($L_4\!\to\!L_1$) from three immutable Locked Evaluation Layers $\mathcal{M}=(\text{Sandbox},\,\text{Gateway},\,\text{Judge})$. \textbf{(02)} Strictly on the practice set $\mathcal{D}_{\mathrm{evo}}$ ($25\%$), \textsc{Evolver} diagnoses the lowest failing layer bottom-up ($L_4\!\to\!L_1$) from behavioral signals $\phi(\mathcal{T}^*)$ and proposes a constrained single-layer edit guided by ledger $\mathcal{L}$; each candidate then runs under $\mathcal{M}$ and passes a three-state verification gate (\texttt{Accept}/\texttt{Reject}/\texttt{Invalidate}), logging outcomes to $\mathcal{L}$ and escalating prompt-layer stalls to $L_2$. \textbf{(03)} Only the final incumbent $H^*$ crosses the zero-leak barrier for one-shot evaluation on the sealed blind test set $\mathcal{D}_{\mathrm{test}}$ ($75\%$), with no test feedback crossing back.}
\label{fig:architecture}
\end{figure}

To address the three failures identified in \Cref{sec:preliminary}, we present a test-time harness evolution framework called \textbf{\method}. \method{} keeps the parameters $\theta$ of the agent's backbone LLM $f_\theta$ strictly frozen and decouples a search harness into two parts, as illustrated in \Cref{fig:architecture}: four \emph{Evolvable Execution Layers} $H = (L_1, L_2, L_3, L_4)$ that govern search behavior, and three \emph{Locked Evaluation Layers} $\mathcal{M}$ that govern evaluation integrity. We partition open-world search tasks into a compact practice set $\mathcal{D}_{\mathrm{evo}}$ covering $25\%$ of the tasks and a sealed blind test set $\mathcal{D}_{\mathrm{test}}$ covering the remaining $75\%$. Running a harness across $\mathcal{D}_{\mathrm{evo}}$ produces a rollout batch $\mathcal{T}$ of execution trajectories and a mean score $J_{\mathrm{evo}}$.

Built on this seven-layer design in \Cref{sec:method-layers}, \method{} initializes the \emph{incumbent} harness to the seed $H^* \leftarrow H_0$, and runs a four-step evolution loop strictly on $\mathcal{D}_{\mathrm{evo}}$ for budget $T$, detailed in \Cref{sec:method-loop}. Each iteration \emph{Diagnoses} the lowest failing layer bottom-up from behavioral telemetry, \emph{Edits} that target layer using history from a persistent \emph{evolution ledger} $\mathcal{L}$, \emph{Runs} the candidate under $\mathcal{M}$, and \emph{Gates} it with a three-state verdict before logging the outcome. Once evolution finishes, only the final incumbent $H^*$ is evaluated once on $\mathcal{D}_{\mathrm{test}}$, with no test feedback ever crossing back.

\subsection{Seven-Layer Harness Breakdown}
\label{sec:method-layers}

To keep failures traceable to a single component while preventing evaluation noise from misleading optimization, \method{} physically separates the Evolvable Execution Layers $H$ from the Locked Evaluation Layers $\mathcal{M}$.

\textbf{Evolvable Execution Layers $H = (L_1, L_2, L_3, L_4)$.}
The optimizer acts over four hierarchically stacked, role-separated layers, indexed top-to-bottom in \Cref{fig:architecture} with $L_1$ at the top and $L_4$ at the bottom. Evidence flows in the opposite direction from $L_4$ upward to $L_1$. This matters for diagnosis: a defect in a lower layer propagates upward and degrades higher layers, whereas an upper layer defect does not break lower-layer evidence acquisition. We therefore describe the layers in the order of evidence flow.
\begin{enumerate}[leftmargin=1.4em,itemsep=2pt,topsep=2pt]
    \item \textbf{$L_4$ Retrieval Tools:} Controls how the agent accesses and filters web content. The optimizer can adjust which tools are exposed, how tool descriptions and parameter schemas are written, and how tool formats and malformed arguments are handled. It can also change how searches and page fetches run through batching, parallelism, and deduplication, as well as how fetched pages are processed afterward through length limits, content extraction, and error fallbacks.
    \item \textbf{$L_3$ Evidence Memory:} Governs how acquired evidence survives long trajectories under finite context limits. To support persistent external memory, the optimizer can adjust note storage and reading interfaces along with how notes are structured and linked to source URLs. To keep context clean and stable, it can also remove unused default instructions, tune effective context windows and automatic compaction thresholds, and shape summary handoffs across context resets.
    \item \textbf{$L_2$ Loop Control:} Controls execution flow, resource limits, and recovery behavior. The optimizer can modify how research budgets are counted and reported, along with hard limits on tool calls and wall-clock time. It can also adjust how final outputs are captured, cleaned, and checked for completeness, whether incomplete runs automatically resume, and whether single-pass runs expand into multi-pass loops with safety checks and rollback rules.
    \item \textbf{$L_1$ Research Planning:} Controls high-level task organization, writing quality, and session behavior through system instructions. The optimizer can adjust multi-stage research workflows, task breakdown, and pacing, along with standards for analysis depth, citations, and output formatting. It can also refine rules for when the agent must call tools instead of ending early, guidelines on tool usage, overall prompt length, and runtime fields injected into the prompt.
\end{enumerate}

\textbf{Locked Evaluation Layers $\mathcal{M}$.}
Beneath $H$, the bottom three layers form a fixed evaluation floor that the optimizer cannot modify. The \textbf{Sandbox} isolates each task in a fresh container with direct public internet access disabled, ensuring every web request goes through audited tools rather than shell bypasses. The \textbf{Gateway} proxies all search and page-fetch traffic to enforce anti-leakage blocklists, disable cross-run caching and log upstream errors. Finally, the \textbf{Judge} uses a version-pinned evaluator. Missing, empty, or timed-out outputs receive a score of zero, so failed runs remain in the evaluation rather than being excluded from the average score.

\subsection{The SearchEvo Evolution Loop}
\label{sec:method-loop}

\textbf{Bottom-Up Diagnosis.}
\label{sec:method-waterfall}
In \method{}, harness evolution is driven by \textsc{Evolver}, an outer LLM optimizer distinct from the frozen search backbone $f_\theta$ and restricted to $\mathcal{D}_{\mathrm{evo}}$. After each rollout batch $\mathcal{T}^*$, \method{} provides \textsc{Evolver} with the current incumbent $H^*$, the evolution ledger $\mathcal{L}$, and a compact diagnostic profile comprising judge-independent behavioral signals $\phi(\mathcal{T}^*)$, per-task grading results, and brief digests of failed or low-scoring trajectories.

Once the verification gate confirms that the Locked Evaluation Layers $\mathcal{M}$ are free of infrastructure failures, \textsc{Evolver} reviews this diagnostic profile bottom-up across $L_4 \to L_3 \to L_2 \to L_1$ and selects the lowest layer showing clear evidence of failure as the primary bottleneck $\ell^* \in \{L_4, L_3, L_2, L_1\}$. Working upward ensures that retrieval defects, memory loss, and unbounded loops are fixed before high-level planning prompts are rewritten.

\textbf{Targeted Layer Editing.}
Given the target layer $\ell^*$, \textsc{Evolver} draws on recurring failure patterns across weak tasks and prior outcomes in $\mathcal{L}$ to generate a single candidate harness $H'_t = \mathrm{Edit}(H^*, \ell^*, \phi(\mathcal{T}^*), \mathcal{L})$. Three constraints keep each edit clean and general. (i) Each edit focuses on one primary layer $\ell^*$, allowing only small interface updates in an adjacent layer when needed to keep neighboring layers aligned. (ii) Before running $H'_t$, \textsc{Evolver} writes down which behavioral signal and evaluation metric should improve, rather than justifying edits only after seeing the score. (iii) Every edit must stay general-purpose, avoiding benchmark names, topics from $\mathcal{D}_{\mathrm{evo}}$, or specific examples.

\textbf{Verification and Escalation.}
\label{sec:method-gate}
\method{} then evaluates $H'_t$ on $\mathcal{D}_{\mathrm{evo}}$ under $\mathcal{M}$, comparing the resulting rollout batch $\mathcal{T}'_t$ and mean score $J_{\mathrm{evo}}(H'_t)$ task by task against $H^*$ to assign one of three verdicts:
\begin{equation}
G(H'_t, H^*) =
\begin{cases}
\texttt{Invalidate}, & \text{if an infrastructure fault or widespread missingness occurs under } \mathcal{M}, \\[3pt]
\texttt{Accept}, & \text{if operational safety checks pass and } H'_t \text{ yields a clear score gain} \\
                 & \text{or holds score while confirming the anticipated improvements}, \\[3pt]
\texttt{Reject}, & \text{otherwise}.
\end{cases}
\label{eq:gate}
\end{equation}
An \texttt{Invalidate} verdict discards the run so $\mathcal{M}$ can be repaired and re-evaluated without penalizing $H'_t$, an \texttt{Accept} verdict promotes $H'_t$ to the new incumbent $H^*$, and a \texttt{Reject} verdict rolls back to $H^*$. Every outcome $(H'_t, \ell^*, \phi(\mathcal{T}'_t), J_{\mathrm{evo}}(H'_t), v_t)$ is logged to $\mathcal{L}$ for subsequent iterations. To escape single-pass prompt plateaus, \method{} tracks consecutive rejections on $L_1$ and $L_3$ with a stall counter $c_{\mathrm{stall}}$. Once $c_{\mathrm{stall}}$ reaches a stall limit $\tau_{\mathrm{stall}}$, the next iteration escalates to executable code in $L_2$ Loop Control, such as adding a bounded multi-pass verification loop, and resets $c_{\mathrm{stall}} \leftarrow 0$ upon any acceptance.

%% file: sections/experiments.tex
\section{Experiments}
\label{sec:experiments}

\subsection{Experimental Setup}
\label{sec:exp-setup}

\textbf{Backbone Models.}
We evaluate \method{} on three backbone LLMs across three parameter scales: \texttt{DeepSeek-V4.1-Flash-1017} ($552\text{B}$ MoE backbone) at the frontier scale, \texttt{Qwen3.8-27B} at the mid-size scale, and \texttt{Qwen3.5-9B} at the compact scale. Model weights remain strictly frozen throughout evolution and evaluation. 

\textbf{Benchmarks.}
We evaluate on four open-web benchmarks organized into two task types according to the form of their expected outputs: \emph{open-ended report generation} and \emph{verifiable answer generation}. In open-ended report generation, agents synthesize long-form, citation-grounded research reports. Because no unique reference response exists, performance is assessed using continuous, multidimensional rubrics covering factual accuracy, analytical depth, presentation quality, and citation quality. In verifiable answer generation, agents produce either a concise answer or a complete structured table against a defined ground truth. Performance is evaluated using binary correctness for concise answers and exact matching for structured tables. For open-ended report tasks, we use \textbf{DRACO}~\citep{zhong2026draco} and \textbf{ResearchRubrics}~\citep{sharma2025researchrubrics}, with $100$ and $101$ rubric-graded tasks, respectively. For verifiable-answer tasks, we use \textbf{BrowseComp100}, a short-answer QA benchmark comprising $100$ questions uniformly sampled from $1266$ questions in BrowseComp~\citep{wei2025browsecomp} and scored by three-vote accuracy, and \textbf{WideSearch}~\citep{wong2025widesearch}, a $200$-task bilingual tabular synthesis benchmark evaluated via Item~F1 in our main comparisons. Following \Cref{sec:method}, on the two in-domain benchmarks roughly $25\%$ of tasks serve as the practice set and the rest form the sealed held-out blind test set ($25/75$ on DRACO and $23/77$ on BrowseComp100), whereas ResearchRubrics and WideSearch serve as out-of-domain (OOD) evaluation benchmarks.

\textbf{Baselines and Evaluation Settings.}
We evaluate six open-source harnesses including four general agent CLIs (\textbf{Codex}~\citep{openai2025codex}, \textbf{Claude Code}~\citep{anthropic2025claudecode}, \textbf{Pi}~\citep{zechner2025pi}, and \textbf{DSH}~\citep{deepseek2026dsh}) and two specialized frameworks (\textbf{Agents-A1}~\citep{bai2026agentsa1} and \textbf{MiroFlow~1.7}~\citep{miromind2026miroflow,miromind2026mirothinker}). All models share a $249\text{K}$ context window and a $180\text{K}$ compaction threshold, with temperature=$1.0$, $\text{top\_p}=0.95$, $\text{top\_k}=20$, and presence penalty=$1.5$.

\subsection{Main Results}

\FloatBarrier
\subsubsection{Harness Evolution and Zero-Shot Generalization}
\label{sec:exp-evolution}

\begin{wrapfigure}{r}{0.55\linewidth}
\vspace{-10pt}
\centering
\includegraphics[width=\linewidth]{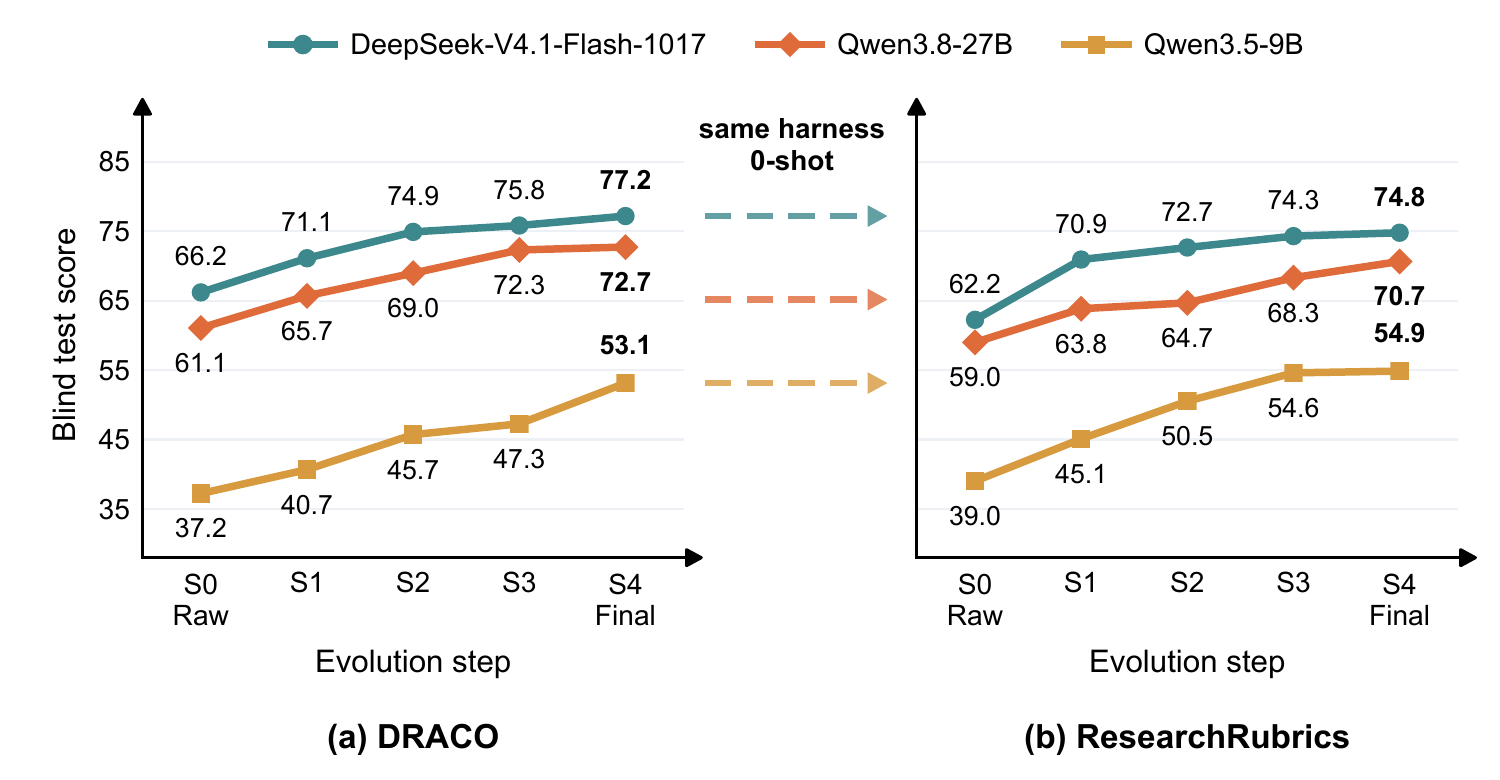}
\vspace{-4pt}
\captionsetup{font=footnotesize}
\caption{\textbf{Harness evolution across model scales and zero-shot generalization to an unseen benchmark.} Harnesses evolve exclusively on the DRACO practice split. Each evolution step (S0--S4) is evaluated on (a) held-out DRACO tasks and transferred without modification to (b) ResearchRubrics, which is never used during evolution. All three frozen backbones improve monotonically on both benchmarks, demonstrating that successive evolution gains extend to held-out tasks and transfer across benchmarks.}
\label{fig:evolution-cross-scale}
\vspace{-8pt}
\end{wrapfigure}

As shown in Figure~\ref{fig:evolution-cross-scale}, harness evolution yields progressive gains across model scales and generalizes across benchmarks. All evolution is restricted to the DRACO practice split ($25$ tasks, $25\%$ of the full benchmark), with backbone weights frozen throughout. We use \texttt{DeepSeek-V4.1-Flash-1017} as the judge and score all missing responses as zero. On the DRACO blind test set, performance improves monotonically from S0 to S4 for all three backbones. \texttt{DeepSeek-V4.1-Flash-1017} improves from $66.2$ to $77.2$ ($+11.0$ points), \texttt{Qwen3.8-27B} from $61.1$ to $72.7$ ($+11.6$), and \texttt{Qwen3.5-9B} from $37.2$ to $53.1$ ($+15.9$). These consistent gains show that successive harness updates benefit held-out tasks beyond the practice set used for evolution.

Furthermore, transferring the harness from each stage unchanged to ResearchRubrics, which is never used during evolution, preserves the monotonic improvement across all three backbones. Evaluated on the $76$-task ResearchRubrics blind-test split shown in \Cref{fig:evolution-cross-scale}(b), scores increase from $62.2$ to $74.8$ for \texttt{DeepSeek-V4.1-Flash-1017}, from $59.0$ to $70.7$ for \texttt{Qwen3.8-27B}, and from $39.0$ to $54.9$ for \texttt{Qwen3.5-9B}, yielding gains of $12.6$, $11.7$, and $15.9$ points, respectively (full $101$-task OOD Overall scores are reported in \Cref{tab:native-baselines} and \Cref{fig:hero}(d)). The comparable gains on DRACO and ResearchRubrics support the cross-benchmark transferability of the evolved harnesses. The $9\text{B}$ backbone achieves the largest absolute improvement on both benchmarks. Moreover, the final $27\text{B}$ system outperforms \texttt{DeepSeek-V4.1-Flash-1017} with its original harness by $6.5$ points on DRACO and $8.5$ points on ResearchRubrics, highlighting the value of harness optimization across model scales.

\FloatBarrier
\subsubsection{Case Study}
\label{sec:exp-case-study}

\begin{figure*}[t]
    \centering
    \includegraphics[width=\textwidth]{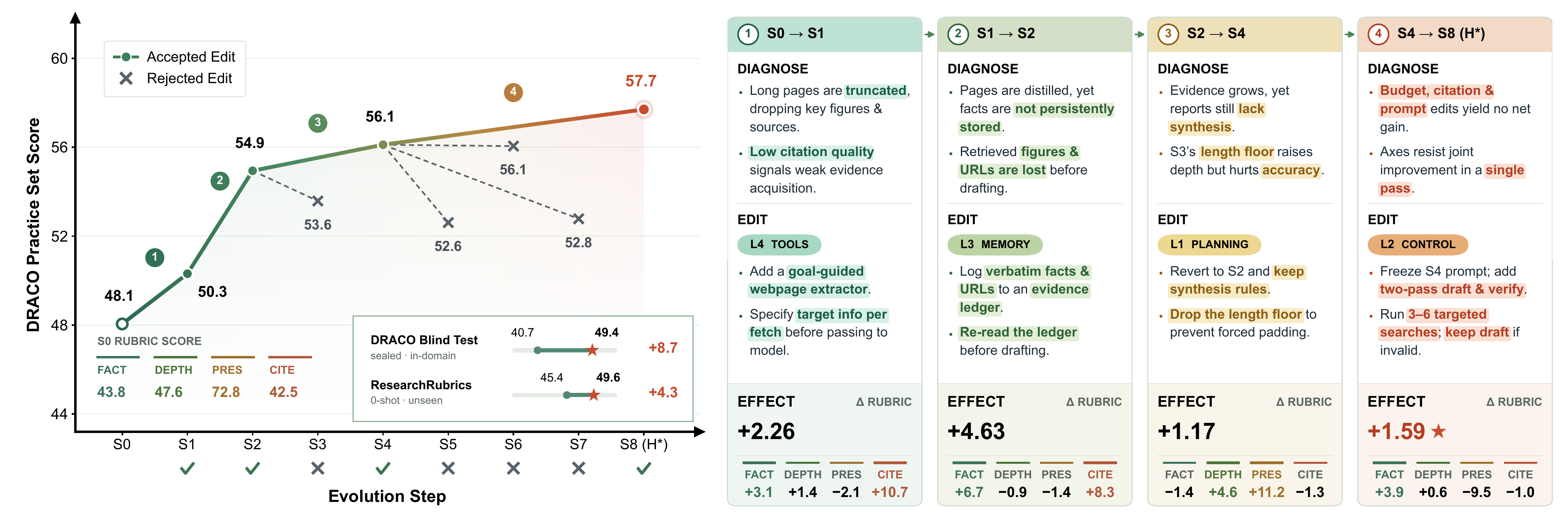}
    \caption{\textbf{Diagnosis-guided harness evolution on {\mdseries\texttt{Qwen3.5-9B}}.}
    \textbf{Left: }eight candidate updates yield four accepted improvements and four
    rollbacks on DRACO $\mathcal{D}_{\mathrm{evo}}$, with final gains transferring to held-out
    DRACO and ResearchRubrics tasks.
    \textbf{Right: }failure diagnoses, layer-specific edits, and effects in four
    rubric dimensions: factual accuracy (FACT), breadth and depth of
    analysis (DEPTH), presentation quality (PRES), and citation quality
    (CITE). }
    \label{fig:case-study}
\end{figure*}

Figure~\ref{fig:case-study} illustrates a standalone from-scratch evolution run on \texttt{Qwen3.5-9B} starting from an $11$-line minimal seed prompt (distinct from the cross-scale ladder in \Cref{fig:evolution-cross-scale} and \Cref{tab:native-baselines}). Evolution is conducted exclusively on the $25$ tasks in the DRACO practice split, capped at four accepted updates. Checkpoints S0--S8 are indexed by candidate attempt; across eight attempts, four are accepted and four are rolled back, yielding the retained path $\text{S0} \to \text{S1} \to \text{S2} \to \text{S4} \to \text{S8}$.

\begin{itemize}[leftmargin=1.4em,itemsep=2pt,topsep=2pt]
    \item \textbf{S0 $\rightarrow$ S1: Recovering truncated evidence.}
    Low citation quality is traced to raw webpage truncation, which excludes key figures and sources from the context. The system introduces goal-guided webpage extraction, improving citation quality by $10.7$ points and the overall score from $48.05$ to $50.31$.

    \item \textbf{S1 $\rightarrow$ S2: Retaining retrieved facts.}
    Trajectories reveal that retrieved values and URLs are lost before writing. A verbatim fact ledger links facts to sources and is reread before drafting, raising factual accuracy by $6.7$ points and the overall score to $54.94$.

    \item \textbf{S2 $\rightarrow$ S3 $\rightarrow$ S4: Improving synthesis without forcing length.}
    Reports remain shallow despite better evidence coverage. Adding synthesis requirements and a $25{,}000$-character length floor improves analytical depth but reduces factual accuracy, lowering the score to $53.58$. After reverting to S2, the system retains the synthesis requirement without the length floor, reaching $56.11$.

    \item \textbf{S4 $\rightarrow$ S5/S6/S7: Rejecting ineffective refinements.}
    Rising tool usage, imprecise citations, and a growing prompt motivate three independent attempts: tighter budgets, precision and anti-repetition rules, and prompt compression. All fail to improve upon S4 and are reverted. Notably, citation quality rises by $14.0$ points under S6, but presentation quality falls by $6.4$ points, leaving the overall score essentially unchanged.

    \item \textbf{S4 $\rightarrow$ S8: Separating drafting from verification.}
    Repeated failures motivate a shift from prompt edits to execution control. Keeping the S4 prompt unchanged, a two-pass controller generates a draft and resumes the session for $3$--$6$ targeted verification searches, retaining the draft if the revision is invalid. The score increases to $57.70$, and the update is accepted.
\end{itemize}

Evaluated once after locking $H^*$ (\texttt{S8}), the final harness gains $9.65$ points on the DRACO practice set ($48.05 \to 57.70$), $8.73$ points on the sealed $75$-task DRACO blind test set ($40.68 \to 49.41$, yielding $51.49$ overall on DRACO-100), and $4.29$ points under zero-shot transfer to all $101$ unseen ResearchRubrics tasks ($45.35 \to 49.64$). This case illustrates how failure diagnosis, selective rollback, and execution-level changes can produce improvements that generalize beyond the tasks used for evolution.

\subsubsection{Cross-Scale Comparison Against External Harnesses}
\label{sec:exp-baselines}

\begin{table}[t]
\centering
\caption{\textbf{Main comparison against six external harnesses across three frozen backbones and four benchmarks.} Benchmarks are grouped into \textbf{Report Generation Tasks} (rubric score on $[0,100]$ for in-domain DRACO and out-of-domain ResearchRubrics) and \textbf{Verifiable Answer Tasks} (three-vote Acc.~(\%) for in-domain BrowseComp100 and Item~F1~(\%) for out-of-domain WideSearch). Here \textbf{ID} denotes \emph{in-domain} and \textbf{OOD} denotes \emph{out-of-domain}: we report \textbf{ID Held-Out} and \textbf{ID Overall} on in-domain benchmarks and \textbf{OOD Overall} on out-of-domain benchmarks using the final evolved harness, strictly assigning zero to missing outputs. Within each scale and column, the best score is shown in \gain{bold teal} and the second-best is \underline{underlined}.}
\label{tab:native-baselines}
\scriptsize
\renewcommand{\arraystretch}{1.22}
\setlength{\tabcolsep}{3.0pt}
\setlength{\aboverulesep}{0pt}
\setlength{\belowrulesep}{0pt}
\setlength{\extrarowheight}{1.2pt}
\begin{tabularx}{\linewidth}{@{}l l >{\hsize=0.98\hsize\centering\arraybackslash}X >{\hsize=0.85\hsize\centering\arraybackslash}X >{\hsize=1.28\hsize\centering\arraybackslash}X >{\hsize=0.98\hsize\centering\arraybackslash}X >{\hsize=0.85\hsize\centering\arraybackslash}X >{\hsize=1.06\hsize\centering\arraybackslash}X@{}}
\toprule
 & & \multicolumn{3}{c}{\rule{0pt}{9.0pt}\fontsize{6.4}{7.5}\selectfont\textbf{Report Generation Tasks}} & \multicolumn{3}{c}{\fontsize{6.4}{7.5}\selectfont\textbf{Verifiable Answer Tasks}} \\
\cmidrule(lr){3-5} \cmidrule(lr){6-8}
 & & \multicolumn{2}{c}{\rule{0pt}{8.0pt}\fontsize{6.4}{7.5}\selectfont\textbf{DRACO}} & {\fontsize{6.4}{7.5}\selectfont\textbf{ResearchRubrics}} & \multicolumn{2}{c}{\fontsize{6.4}{7.5}\selectfont\textbf{BrowseComp100}} & {\fontsize{6.4}{7.5}\selectfont\textbf{WideSearch}} \\
\cmidrule(lr){3-4} \cmidrule(lr){5-5} \cmidrule(lr){6-7} \cmidrule(lr){8-8}
\multirow{-3}{*}{\fontsize{6.4}{7.5}\selectfont\textbf{Model Scale}} & \multirow{-3}{*}{\fontsize{6.4}{7.5}\selectfont\textbf{Harness}} & \rule[-3.2pt]{0pt}{9.5pt}ID~Held-Out & ID~Overall & OOD~Overall & ID~Held-Out & ID~Overall & OOD~Overall \\
\midrule
 & Codex & $66.19$ & $67.42$ & $62.00$ & $84.42$ & $85.00$ & $74.80$ \\
 & Claude Code & \underline{$71.95$} & $71.75$ & $65.33$ & $72.73$ & $75.00$ & $73.31$ \\
 & Pi & $70.88$ & $70.87$ & \underline{$68.29$} & $85.71$ & $86.00$ & \underline{$77.94$} \\
 & DSH & $71.24$ & \underline{$72.14$} & $68.11$ & \underline{$88.31$} & \underline{$87.00$} & $75.01$ \\
 & Agents-A1 & $70.63$ & $71.88$ & $67.62$ & $75.32$ & $76.00$ & $72.59$ \\
 & MiroFlow 1.7 & $71.01$ & $71.96$ & $65.41$ & $79.22$ & $77.00$ & $66.14$ \\
\klingrow \cellcolor{white}\multirow{-7}{*}{\shortstack[l]{\texttt{DeepSeek-V4.1-}\\\texttt{Flash-1017}}} & \textbf{Ours: \method{}} & \gain{$77.18$} & \gain{$77.69$} & \gain{$74.57$} & \gain{$92.21$} & \gain{$92.00$} & \gain{$82.50$} \\
\midrule
 & Codex & $61.07$ & $63.49$ & $57.16$ & $50.65$ & $46.00$ & \underline{$69.89$} \\
 & Claude Code & $63.50$ & $65.62$ & $64.54$ & \underline{$57.14$} & \underline{$56.00$} & $56.03$ \\
 & Pi & $62.72$ & $64.13$ & $64.17$ & $55.84$ & $53.00$ & $64.43$ \\
 & DSH & \underline{$64.44$} & \underline{$66.11$} & \underline{$65.88$} & $49.35$ & $48.00$ & $69.19$ \\
 & Agents-A1 & $61.22$ & $63.60$ & $59.53$ & $45.45$ & $43.00$ & $68.09$ \\
 & MiroFlow 1.7 & $60.16$ & $61.73$ & $61.87$ & $54.55$ & $51.00$ & $68.85$ \\
\klingrow \cellcolor{white}\multirow{-7}{*}{\texttt{Qwen3.8-27B}} & \textbf{Ours: \method{}} & \gain{$72.72$} & \gain{$74.12$} & \gain{$70.51$} & \gain{$74.03$} & \gain{$73.00$} & \gain{$76.50$} \\
\midrule
 & Codex & $37.24$ & $38.43$ & $39.20$ & \underline{$28.57$} & \underline{$24.00$} & $48.62$ \\
 & Claude Code & $38.55$ & $40.28$ & $41.41$ & $19.48$ & $16.00$ & \underline{$49.82$} \\
 & Pi & $40.73$ & $42.51$ & $43.52$ & $18.18$ & $14.00$ & $48.46$ \\
 & DSH & \underline{$41.95$} & \underline{$42.76$} & \underline{$47.64$} & $25.97$ & $23.00$ & $46.05$ \\
 & Agents-A1 & $34.92$ & $36.58$ & $42.01$ & $22.08$ & $18.00$ & $45.89$ \\
 & MiroFlow 1.7 & $37.10$ & $38.29$ & $42.95$ & $23.38$ & $23.00$ & $35.08$ \\
\klingrow \cellcolor{white}\multirow{-7}{*}{\texttt{Qwen3.5-9B}} & \textbf{Ours: \method{}} & \gain{$53.14$} & \gain{$52.85$} & \gain{$54.67$} & \gain{$37.66$} & \gain{$30.00$} & \gain{$55.15$} \\
\bottomrule
\end{tabularx}
\end{table}

For each of the three backbone models across parameter scales, we perform $4$ steps of harness evolution, yielding $5$ checkpoints from the raw baseline \texttt{S0} to the final version \texttt{S4}. Evolution steps count only accepted (\texttt{Accept}) updates; rejected and invalidated candidates are excluded. All candidate edits are proposed and evaluated strictly on the practice set, while the held-out test set never participates in candidate selection. After evolution concludes, we compare each model's final harness against six open-source external harnesses across four benchmarks. To keep evaluation consistent and cost-effective across all scales, harnesses, and evolution checkpoints, all controlled experiments share a unified evaluation protocol using \texttt{DeepSeek-V4.1-Flash-1017} as the judge and strictly assigning a score of zero to missing outputs. \Cref{tab:native-baselines} reports \textbf{ID Held-Out} and \textbf{ID Overall} scores on the two in-domain benchmarks (DRACO and BrowseComp100) and \textbf{OOD Overall} scores on the two out-of-domain benchmarks (ResearchRubrics and WideSearch). \method{} achieves the highest score in every column across all three model scales, with tool-call efficiency analyzed separately in \Cref{fig:hero}(c) and \Cref{sec:exp-efficiency}.

\textbf{Performance gains hold consistently across model scales.} On \texttt{DeepSeek-V4.1-Flash-1017}, \method{} achieves $77.69$ ID Overall on DRACO and $74.57$ OOD Overall on ResearchRubrics, outperforming the strongest external baseline on each benchmark by $+5.55$ and $+6.28$ points, respectively, while reaching $92.00\%$ on BrowseComp100 and $82.50\%$ on WideSearch. On \texttt{Qwen3.8-27B}, overall scores reach $74.12$ on DRACO and $70.51$ on ResearchRubrics, exceeding the strongest external baselines by $+8.01$ and $+4.63$ points, while BrowseComp100 accuracy improves from $56.00\%$ to $73.00\%$. On \texttt{Qwen3.5-9B}, \method{} attains the largest margins on report generation, improving DRACO overall score by $+10.09$ points to $52.85$ and ResearchRubrics by $+7.03$ points to $54.67$, with consistent gains on ID Held-Out splits as well. Notably, the evolved \texttt{Qwen3.8-27B} model surpasses all six external harnesses paired with the $552\text{B}$ backbone on both DRACO and ResearchRubrics, indicating that a more effective harness can bridge a substantial gap in model scale. Moreover, as analyzed in \Cref{sec:exp-efficiency}, these higher scores stem from more efficient tool use rather than simply increasing the volume of exploration.

\textbf{Comparison with Frontier Models.} Because external frontier systems and harnesses do not publish per-task results, we compare on full-benchmark metrics here. We further evaluate \texttt{DeepSeek-V4.1-Flash-1017} equipped with \method{} without a predefined cap on evolution steps, restricting comparisons to frontier models of comparable scale. External reference scores are drawn from published technical reports and official model releases: specifically, ResearchRubrics reference scores follow the Baidu \texttt{ERNIE~5.5} technical report, DRACO reference scores follow the \texttt{LongCat~2.5} technical report, and BrowseComp and WideSearch baselines follow each model's official release report. To align strictly with the published scoring protocols for the two report-generation benchmarks and avoid judge-induced bias, we re-evaluate ResearchRubrics and DRACO with \texttt{Opus~5} as the judge.\footnote{All controlled multi-scale comparisons in \Cref{tab:native-baselines} and \Cref{fig:hero}(d) instead use \texttt{DeepSeek-V4.1-Flash-1017} as a uniform, cost-effective judge across all harnesses and evolution steps.} As shown in \Cref{fig:hero}(b), \method{} achieves $82.4$ on ResearchRubrics, exceeding the strongest external result shown (\texttt{LongCat~2.5} at $81.0$). On DRACO, it reaches $86.4$, outperforming \texttt{ERNIE~5.5} at $84.9$ while remaining below \texttt{Hunyuan~4} at $90.7$. On the full BrowseComp benchmark of $1{,}266$ questions, it achieves $88.3\%$ accuracy. Transferring the harness unchanged to WideSearch yields $81.7\%$ Item~F1, improving over the original configuration by $6.9$ percentage points (with further task-specific evolution reaching $82.50\%$ in \Cref{tab:native-baselines}). These results demonstrate that harness evolution delivers frontier-competitive performance while keeping backbone weights strictly frozen.

\subsection{Efficiency Analysis}
\label{sec:exp-efficiency}

\begin{figure*}[t]
    \centering
    \includegraphics[width=\textwidth]{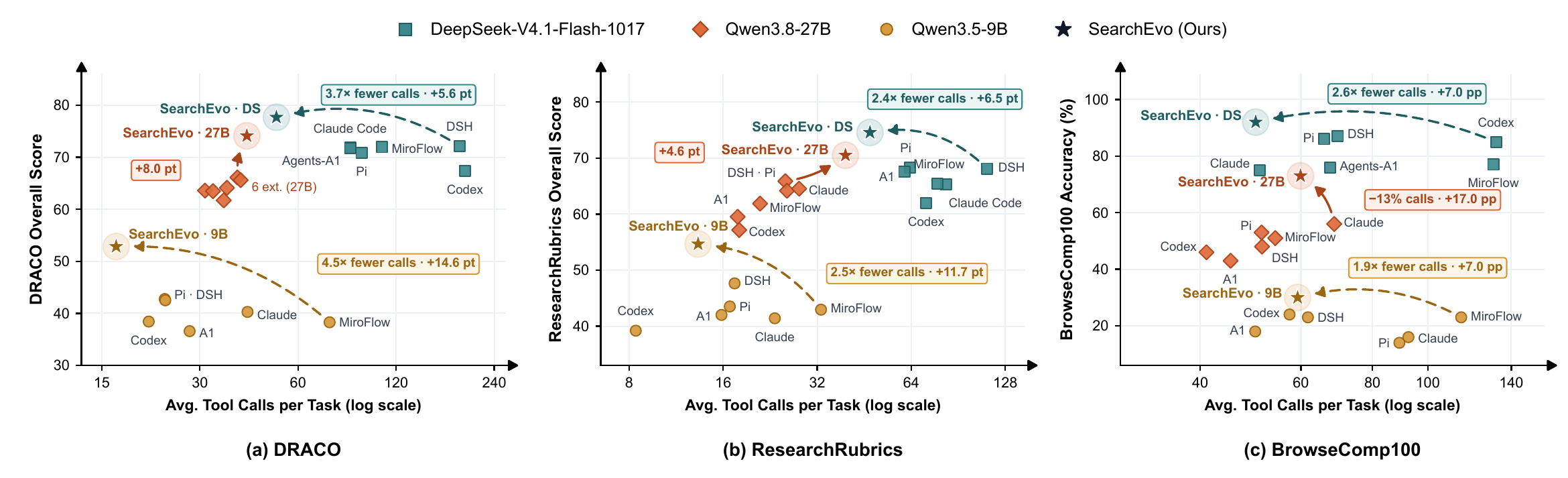}
    \vspace{-4pt}
    \captionsetup{font=footnotesize}
    \caption{\textbf{Performance and tool-call efficiency across three model scales on DRACO, ResearchRubrics, and BrowseComp100.} Each color/shape group denotes a frozen backbone (\texttt{DeepSeek-V4.1-Flash-1017}, \texttt{Qwen3.8-27B}, or \texttt{Qwen3.5-9B}) evaluated across six external harnesses and \method{} (stars) using full-benchmark score and average tool calls per task (log scale; top-left is better). Complementing WideSearch in \Cref{fig:hero}(c), \method{} dominates the performance--efficiency frontier across both open-ended report generation and multi-hop verifiable QA.}
    \label{fig:rr-efficiency}
\end{figure*}

\begin{figure*}[t]
    \centering
    \includegraphics[width=\textwidth]{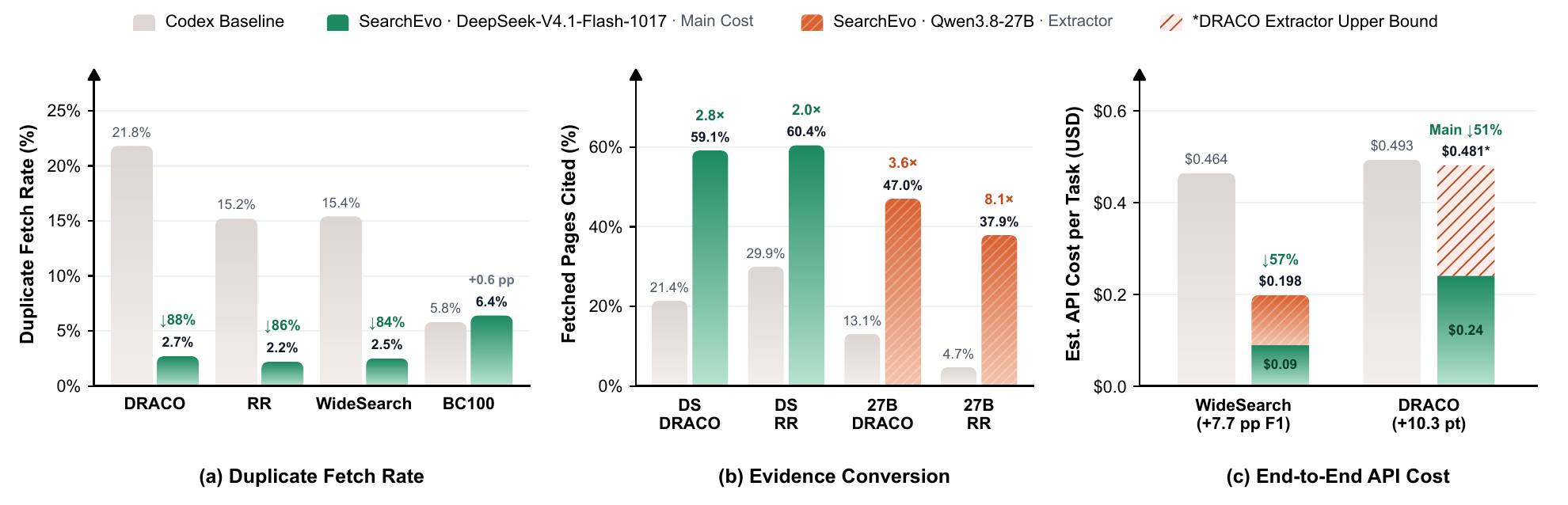}
    \vspace{-4pt}
    \captionsetup{font=footnotesize}
    \caption{\textbf{Underlying efficiency mechanics of \method{} across benchmarks and model scales.} \textbf{(a)}~On \texttt{DeepSeek-V4.1-Flash-1017}, batched $L_4$ tool interfaces substantially reduce duplicate URL fetches on DRACO, ResearchRubrics, and WideSearch while remaining low on BrowseComp100. \textbf{(b)}~Fetch-to-citation evidence conversion improves consistently across both \texttt{DeepSeek-V4.1-Flash-1017} and \texttt{Qwen3.8-27B}. \textbf{(c)}~On \texttt{DeepSeek-V4.1-Flash-1017}, end-to-end API cost drops sharply on WideSearch and main-model cost falls by over half on DRACO while keeping total upper-bound cost below Codex, with all USD costs estimated from measured token usage at public API list prices.}
    \label{fig:eff-mechanics}
\end{figure*}

\textbf{Performance--Efficiency Trade-offs.}
Figure~\ref{fig:rr-efficiency} and Figure~\ref{fig:hero} show that \method{} consistently shifts the performance--efficiency frontier upward and to the left across all three model scales by reducing redundant retrieval and adapting exploration depth to model capacity. On \texttt{DeepSeek-V4.1-Flash-1017}, \method{} outperforms all six external baselines across all four benchmarks while cutting tool calls by $2.4\times$ to $6.1\times$. On \texttt{Qwen3.8-27B}, more targeted exploration enables the evolved model to surpass every external harness paired with the $552\text{B}$ backbone on both report-generation benchmarks while also reducing calls on verifiable-answer tasks. On \texttt{Qwen3.5-9B}, \method{} curbs unproductive over-exploration, achieving double-digit quality gains with up to $6.9\times$ fewer tool calls than strong external baselines.

\textbf{Batching and Evidence Utilization.}
Execution traces in Figure~\ref{fig:eff-mechanics} show that these call reductions stem from higher per-call throughput and less redundant retrieval rather than shallower search. Across model scales on DRACO, batched tool interfaces raise web operations per tool call from $1.0$ to roughly $2.7$--$3.5$. On \texttt{DeepSeek-V4.1-Flash-1017}, duplicate URL fetches drop by $84\%$--$88\%$ across DRACO, ResearchRubrics, and WideSearch while remaining low on BrowseComp100. At the same time, the share of fetched pages actually cited in final reports rises by $2.0\times$--$2.8\times$ on \texttt{DeepSeek-V4.1-Flash-1017} and by $3.6\times$--$8.1\times$ on \texttt{Qwen3.8-27B}, confirming substantially higher evidence utilization.

\textbf{Context Management and End-to-End Cost.}
Goal-guided webpage extraction and external evidence notes also relieve context pressure and lower monetary cost, as summarized in Figure~\ref{fig:eff-mechanics}. On \texttt{DeepSeek-V4.1-Flash-1017}, average context compactions per task fall sharply from over one per task to well below $0.3$ on both DRACO and WideSearch, and removing extraction in a paired ResearchRubrics ablation degrades quality on tasks where extra compactions are triggered. Estimated from measured token usage at published API list prices including auxiliary extraction calls, end-to-end cost on WideSearch drops by $57\%$ while Item~F1 rises by $7.7$ percentage points, and main-model cost on DRACO falls by $51\%$ with total upper-bound cost still below Codex alongside a $10.3$-point score gain. Overall, harness evolution improves output quality while simultaneously reducing interaction, context, and API cost overhead.

%% file: sections/limitations.tex
\section{Limitations and Broader Impact}
\label{sec:limitations}

\paragraph{Limitations.}
While \method{} demonstrates strong empirical gains across model scales and open-web search benchmarks, several natural scope boundaries remain for future exploration. First, our current study focuses on text-based open-web information seeking and research synthesis; extending the layered harness framework to broader interactive settings, such as multimodal browsing, graphical user interface manipulation, and multi-agent collaboration, is a promising next step. Second, because open-web agents operate over a continuously changing internet, live web sources and search ecosystems naturally evolve over time, making continual or periodic harness adaptation an interesting avenue for long-term deployment. Finally, we intentionally keep backbone weights frozen in this work to isolate the effect of test-time harness evolution; integrating \method{} with reinforcement learning or post-training to jointly co-evolve model parameters and execution harnesses remains an exciting direction for future research.

\paragraph{Broader Impact.}
By showing that model-adaptive harness evolution narrows the capability gap between compact open-weight models and much larger frontier systems without costly retraining, \method{} lowers the compute barrier to deploying capable research agents. Methodologically, strict practice--test isolation, zero-cache evaluation, and failure-driven diagnosis support more reproducible and leakage-resistant agent benchmarking. Conversely, stronger autonomous web agents carry practical deployment risks, including excessive automated traffic on web infrastructure, uncritical amplification of inaccurate or outdated online information, and potential misuse for large-scale unauthorized data collection. Responsible real-world deployment therefore requires coupling evolved agent harnesses with operational safeguards, including domain access controls, conservative rate limiting, and transparent source provenance.

%% file: sections/conclusion.tex
\section{Conclusion}
\label{sec:conclusion}

We introduced \method{}, a test-time harness evolution framework showing that open-web search capability depends as much on harness design as on model weights. Keeping backbone parameters strictly frozen, \method{} separates four \emph{Evolvable Execution Layers} (retrieval tools, evidence memory, loop control, and research planning) above three \emph{Locked Evaluation Layers} (sandbox isolation, zero-cache retrieval, and strict scoring). Through a practice-only \emph{Diagnose--Edit--Run--Gate} loop, it localizes bottlenecks bottom-up from behavioral signals, applies ledger-guided single-layer edits with escalation to executable loop control, and filters candidates via a three-state gate before one-shot blind evaluation.

Across three frozen backbones (\texttt{DeepSeek-V4.1-Flash-1017}, \texttt{Qwen3.8-27B}, and \texttt{Qwen3.5-9B}) and four open-web benchmarks, \method{} surpasses six external harnesses by \gain{up to $10.1$ points} on report generation and \gain{$17.0$ pp} on BrowseComp100 while cutting tool calls by \gain{up to $6.9\times$} and cost by \gain{up to $57\%$}. Evolved harnesses deliver monotonic blind-test gains, transfer unchanged to unseen benchmarks with \gain{up to $15.9$-point} zero-shot gains, enable an evolved \gain{$27\text{B}$} model to surpass all \gain{$552\text{B}$} external baselines, and reach \gain{$82.4$} on ResearchRubrics and \gain{$88.3\%$} on full BrowseComp under uncapped evolution---establishing evaluation-grounded harness evolution as a reproducible complement to weight-centric training.